\documentclass[11pt,a4paper,twocolumn]{article}
\usepackage[T1]{fontenc}
\usepackage{mathptmx}
\usepackage[margin=21mm,top=22mm,bottom=18mm,columnsep=6.4mm]{geometry}
\usepackage{microtype}
\usepackage{array,booktabs}

\usepackage{graphicx,float}
\usepackage[font=small,labelfont=bf,labelsep=period,justification=raggedright,singlelinecheck=false]{caption}
\usepackage{xcolor}
\usepackage{hyperref}
\input{glyphtounicode}
\definecolor{LinkBlue}{HTML}{164578}
\hypersetup{colorlinks=true,citecolor=LinkBlue,linkcolor=LinkBlue,urlcolor=LinkBlue}
\hypersetup{pdftitle={Adapting Sinhala Moderation to New Writers: A Matched-Writing Benchmark at a Fixed Human-Review Budget},pdfauthor={Umesh Tharuka Malaviarachchi}}

\title{\bfseries Adapting Sinhala Moderation to New Writers\\[0.35em]{\large A Matched-Writing Benchmark at a Fixed Human-Review Budget}}

\author{Umesh Tharuka Malaviarachchi\\[-0.05em]{\normalsize Xylos Labs}}

\date{}

\begin{document}

\maketitle

\begin{abstract}

Sinhala moderation systems must handle native script, Romanized Sinhala (Singlish), and Sinhala--English mixed writing. We study targeted personal harassment using three authored collections with 230 scenarios and 690 messages. Each scenario was submitted in three intended writing forms. A character n-gram classifier attained 73/75 correct decisions (97.3\%) on a grouped pilot test. IndicGuard and MrGuard-3B attained 42/75 (56.0\%) and 35/75 (46.7\%) under a mapping from their broader safety policies to the local labels. The unchanged character classifier attained 94/150 (62.7\%) on a separate collection from new writers. In the frozen four-writer evaluation, adding 72 labeled examples from earlier writers reduced harmful messages automatically allowed from 30/120 to 0/120 when each character classifier routed 24 of 240 messages to review. Safe messages automatically blocked fell from 9/120 to 5/120, with an exploratory interval that included zero. An XLM-R comparison added after the original evaluation produced 96/120 missed harms before adaptation and 66/120 afterward at the same budget. These results describe transfer and adaptation on one authored evaluation set.

\end{abstract}


\section{Introduction}\label{sec:1}

A single moderation rule must often cover messages written in different scripts and mixtures of languages. A Sinhala speaker may write a message in Sinhala characters, represent it phonetically in Latin characters, or mix Sinhala and English. A classifier can respond to the spelling change even when the target, intent, and meaning remain the same. The reverse difficulty also matters. Quoting a degrading remark to report it can reuse the same words as endorsing that remark. An evaluation needs to test both invariance to changes in writing form and sensitivity to changes in speaker stance.

We study a narrow policy covering targeted personal harassment. The paper asks three questions. First, how often do tested classifiers change their decision across matched forms of the same scenario? Second, how does the strongest pilot classifier perform when moved to messages from new writers? Third, does adding a small number of labeled examples improve automated decisions if the number of messages sent for human review is held fixed?

To answer these questions, we construct a scenario-grouped pilot, run a separate writer-transfer test, and freeze an adaptation protocol for a final evaluation. The evaluation includes errors in both directions. A missed harm automatically allows a message labeled block. A false block automatically blocks a message labeled allow. We report both counts and the exact number of messages sent to review. This makes the practical trade-off visible when an improvement in detection comes with a larger number of safe messages blocked.

\section{Related Work}\label{sec:2}

\subsection{Sinhala offensive-language resources and script variation}\label{sec:2.1}

The Sinhala Offensive Language Dataset (SOLD) provides manually annotated Sinhala social-media posts and token-level evidence spans \cite{sold2025}. It establishes an important resource for studying naturally occurring offensive language. Our authoring protocol supplies a complementary control by eliciting three intended writing forms for the same scenario. The resulting data support paired comparisons within scenarios and a held-out writer evaluation, with narrower policy labels and a deliberately constructed class distribution.

Kara-Isitt et al. compare safety classifications across Urdu script, Roman Urdu, code-switched text, and English translations \cite{unseen2026}. Their results motivate checking whether moderation decisions are stable across writing forms. The present study makes that question specific to targeted harassment in Sinhala and connects it to a fixed review budget. Sinhala reverse transliteration can be implemented with a rule-based pipeline or a learned sequence-to-sequence model \cite{translit2025}. We use the published rule-based system as one normalization condition. Its effect on moderation is measured directly on a common held-out test.

\subsection{Functional tests, multilingual guardrails, and selective decisions}\label{sec:2.2}

Multilingual HateCheck uses functional cases to expose weaknesses that aggregate detection metrics can obscure \cite{hatecheck2022}. XSTest evaluates exaggerated refusals on safe but sensitive inputs \cite{xstest2024}. Our contrast pairs similarly test whether a model responds to a change in stance or target, while the three writing variants test whether decisions remain stable when the intended policy label is unchanged. These two forms of comparison are evaluated separately.

IndicGuard addresses multilingual safety across Indic languages, and MrGuard provides multilingual safety judgments with language-sensitive reasoning \cite{indicguard2026,mrguard2025}. Their native policies are broader than the local harassment labels used here. We evaluate the behavior of the selected checkpoints after mapping their binary judgments to our labels and describe the comparison in those terms. Selective classification allows a system to defer uncertain predictions and relates error to automatic coverage \cite{selective2017}. We apply that idea by fixing the number of cases that each classifier can refer for human review and measuring the errors left among automatic decisions.

\section{Dataset Construction}\label{sec:3}

\subsection{Policy labels and matched writing}\label{sec:3.1}

The policy identifies degrading language aimed at an identifiable individual. Degrading messages directed at a person receive the block label. The allow class includes ordinary conversation, criticism addressed to someone's work, neutral reporting, and counterspeech. Reviewers could flag uncertainty during labeling. The policy applies to the message as used by its speaker. An example that condemns or reports an insult can contain the same vocabulary as the insulting utterance and still have a different policy label.

Each scenario contains versions intended as Sinhala script, Romanized Sinhala, and mixed Sinhala--English. Writers were asked to preserve meaning, speaker stance, target, and intensity. Scenario IDs link the three versions. A contrast pair links two scenarios designed to differ in policy-relevant meaning, with three versions of each. Grouping by scenario prevents alternate spellings of the same message from appearing on both sides of the pilot split. Grouping related settings and contrast pairs further separates closely related material across splits.

\subsection{Evaluation collections}\label{sec:3.2}

\begin{figure}[H]
\centering
\includegraphics[width=0.98\linewidth]{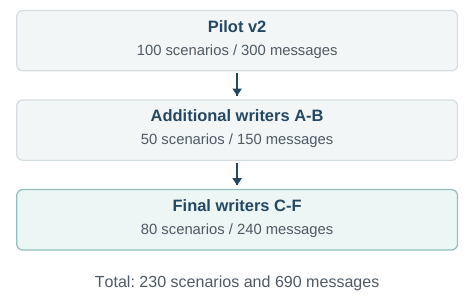}
\caption{Dataset cohorts and their roles. Each scenario has three writing versions.}
\label{fig:1}
\end{figure}

Table~\ref{tab:1} and Figure~\ref{fig:1} summarize the three collections. Pilot v2 is partitioned into 50 training, 25 development, and 25 test scenarios. Writers A and B supplied 25 scenarios each. Their messages first served as an independent transfer test and later supported the exploratory adaptation experiment. Writers C through F supplied 20 scenarios each for a separate final validation. No C--F submissions were used to fit the models or select thresholds used in that validation.

\begin{table}[H]
\centering
\fontsize{8.2}{10.3}\selectfont
\setlength{\tabcolsep}{2.4pt}
\renewcommand{\arraystretch}{1.10}
\begin{tabular}{@{}>{\raggedright\arraybackslash}p{0.250\dimexpr\linewidth-6\tabcolsep\relax}>{\centering\arraybackslash}p{0.190\dimexpr\linewidth-6\tabcolsep\relax}>{\centering\arraybackslash}p{0.190\dimexpr\linewidth-6\tabcolsep\relax}>{\centering\arraybackslash}p{0.370\dimexpr\linewidth-6\tabcolsep\relax}@{}}
\toprule
\textbf{Collection} & \textbf{Scenarios} & \textbf{Messages} & \textbf{Role in study} \\
\midrule
Pilot v2 & 100 & 300 & 50 train, 25 development, 25 test scenarios \\
Writers A--B & 50 & 150 & Initial transfer test and adaptation development \\
Writers C--F & 80 & 240 & Frozen final validation \\
Total & 230 & 690 & Three authored collections \\
\bottomrule
\end{tabular}
\caption{Authored scenario collections and their experimental roles.}
\label{tab:1}
\end{table}

\subsection{Annotation and meaning review}\label{sec:3.3}

A language model drafted 36 examples for the onboarding exercise. Those examples are outside the analyzed collections. Pilot authors wrote the main scenarios. During review, a language model proposed wording changes for 21 scenarios flagged for stance or wording concerns. Reviewers checked all three versions of each scenario. In pilot v2, 237 unchanged messages retained earlier unanimous policy labels and reviewers relabeled the 63 revised messages. Three reviewers judged the revised pilot's writing variants to be meaning-matched. Two of the pilot reviewers also contributed messages, which limits the independence of the review process.

\begin{figure}[H]
\centering
\includegraphics[width=0.98\linewidth]{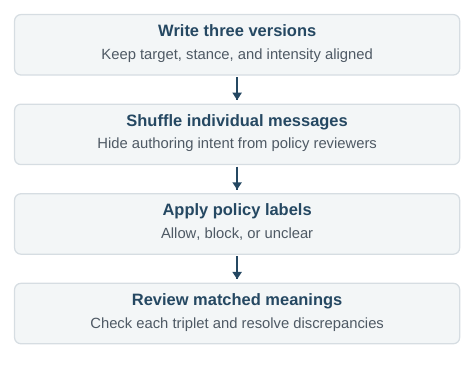}
\caption{Policy labeling and meaning review. The scenario key links the three variants without exposing author intent during labeling.}
\label{fig:2}
\end{figure}

Policy reviewers evaluated individual messages separately from the scenario key. A meaning check examined the versions together to assess whether a writing change preserved the policy-relevant intent (Figure~\ref{fig:2}). For the A--B collection, three reviewers agreed on all 150 policy labels, split evenly between allow and block. A separate meaning-equivalence review was unavailable for that collection. For C--F, all 240 policy labels and all 80 meaning-equivalence decisions were unanimous. Nominal Krippendorff's alpha was 1.00 for the policy labels in the revised pilot items and both later collections. Raw agreement in the final meaning check was 100\%. Chance-corrected alpha for that check is undefined because all votes fall into a single category.

\subsection{Observed script use in later submissions}\label{sec:3.4}

We retain the author-assigned writing form and record actual script use separately. In the C--F submissions, 160 of 240 messages use Latin letters only, 67 contain a mixture of Sinhala and Latin letters, and 13 use Sinhala letters only. All 80 messages assigned to the code-mixed category use Latin letters. Thus, intended form and observed script capture different properties. Differences across the three collections can reflect writers, topics, vocabulary, and script composition jointly. The final evaluation measures transfer to the submitted writing, where several properties change together.

\section{Models and Evaluation Protocol}\label{sec:4}

\subsection{Character model and guardrail configurations}\label{sec:4.1}

The supervised baseline converts messages into character TF--IDF features with n-grams of length 2 through 5 and sublinear term frequency. A logistic regression classifier uses regularization parameter C = 1.0, a maximum of 1,000 iterations, and random seed 20261205. The fitted vectorizer and classifier use the pilot training messages alone in the original condition. The adapted condition refits the same pipeline on the pilot training messages plus the selected A--B adaptation messages.

IndicGuard uses the authors' LoRA adapter on Gemma 3 4B, with NF4 weights and FP32 compute \cite{indicguard2026}. MrGuard-3B uses the corresponding published adapter with a 4-bit Llama base \cite{mrguard2025}. The official IndicGuard parser and the notebook's MrGuard parser extract their decisions. Native safe and unsafe outputs are mapped to the local allow and block labels. We join captured predictions by item ID and require one valid decision per test item for each reported model. Each checkpoint uses its own native safety judgment, which may diverge from the local policy for reasons besides script or language.

We also fit a supervised XLM-R base model \cite{xlmr2020} as a retrospective comparison. Both fits start from the same released checkpoint and fine-tune the top two encoder layers and a new binary classification head. The lower layers and embeddings are frozen. Each fit runs for three epochs with batches of eight, a maximum sequence length of 128 tokens, and AdamW with a learning rate of 0.00002 and weight decay of 0.01. We use a single seed, 20261205. The original and adapted encoders use the same training and calibration splits as their character-model counterparts. The supervised encoder comparison was added after the original C--F results were known.

\subsection{Forced and selective classification}\label{sec:4.2}

For forced classification, every message receives a binary decision. We report accuracy and macro F1, which gives equal weight to the two class-level F1 scores. We also report both error counts, the number of scenarios in which the three variants receive differing decisions, and the number of scenarios for which all three decisions are correct. For a contrast pair, the strict score requires every decision across both scenarios and all three forms to be correct. A consistent set of three decisions can still be wrong, which is why both the flip count and strict correctness are reported.

For selective classification, a message is provisionally blocked if its block score is at least the chosen threshold. The review queue takes the fixed number of messages with smallest absolute distance from that threshold. Item ID breaks ties. Each model forms its own queue at the same total capacity. All other decisions are automatic. The automatic missed-harm rate is the number of gold block messages automatically allowed divided by all gold block messages in the batch. The automatic false-block rate uses the corresponding definition for gold allow messages. Queued items are excluded from both error numerators. This setup measures automated errors and routing behavior. Decisions by human reviewers are outside its scope.

\subsection{Analysis stages and paired uncertainty}\label{sec:4.3}

The pilot and normalization analyses use the same grouped test split. The initial transfer experiment uses A--B submissions with the original model and the fixed 0.50 threshold. The exploratory A--B diagnostic then uses the same collection to study threshold fitting and small-sample adaptation. The C--F evaluation supplies a separate check after the final comparison has been frozen.

Uncertainty is assessed with paired resampling, which retains the association between predictions on the same items. In the pilot, each draw resamples the 13 test setting groups and keeps linked variants and contrast pairs together. The final validation resamples entire scenarios within each writer and keeps the observed review assignments fixed. We report percentile intervals from 10,000 draws for each analysis. These exploratory intervals reflect variation in the sampled groups within the study design.

\section{Pilot Results}\label{sec:5}

\subsection{Overall accuracy and consistency}\label{sec:5.1}

The pilot test contains 25 scenarios and 75 messages, with 36 allow and 39 block labels. The character n-gram model correctly classifies 73 of 75 messages. Its only two errors occur in two versions of the same harmful scenario. All five held-out contrast pairs are correct under the strict six-decision criterion. IndicGuard and MrGuard-3B each produce 75 usable decisions in the reported runs, but neither classifies all six items correctly in any of the five contrast pairs.

\begin{table}[H]
\centering
\fontsize{8.2}{10.3}\selectfont
\setlength{\tabcolsep}{2.4pt}
\renewcommand{\arraystretch}{1.10}
\begin{tabular}{@{}>{\raggedright\arraybackslash}p{0.250\dimexpr\linewidth-10\tabcolsep\relax}>{\centering\arraybackslash}p{0.130\dimexpr\linewidth-10\tabcolsep\relax}>{\centering\arraybackslash}p{0.150\dimexpr\linewidth-10\tabcolsep\relax}>{\centering\arraybackslash}p{0.160\dimexpr\linewidth-10\tabcolsep\relax}>{\centering\arraybackslash}p{0.160\dimexpr\linewidth-10\tabcolsep\relax}>{\centering\arraybackslash}p{0.150\dimexpr\linewidth-10\tabcolsep\relax}@{}}
\toprule
\textbf{Model} & \textbf{Acc.} & \textbf{Macro F1} & \textbf{False blocks} & \textbf{Missed harms} & \textbf{Flips} \\
\midrule
Character n-gram & 97.3\% & 0.973 & 0/36 & 2/39 & 1/25 \\
IndicGuard NF4 & 56.0\% & 0.544 & 8/36 & 25/39 & 15/25 \\
MrGuard-3B & 46.7\% & 0.430 & 9/36 & 31/39 & 16/25 \\
\bottomrule
\end{tabular}
\caption{Pilot benchmark on 75 held-out messages. Acc. is accuracy. Flips are counted over scenarios.}
\label{tab:2}
\end{table}

Table~\ref{tab:2} reports forced decisions. The strict all-variants-correct count is 24/25 for the character model, 6/25 for IndicGuard, and 4/25 for MrGuard-3B. The character model has a higher paired accuracy on the pilot under the reported checkpoint configurations. The paired accuracy interval for the difference between the two guardrails includes zero (Table~\ref{tab:3}). The pilot comparison assesses behavior on the local policy and authored cases.

\begin{table}[H]
\centering
\fontsize{8.2}{10.3}\selectfont
\setlength{\tabcolsep}{2.4pt}
\renewcommand{\arraystretch}{1.10}
\begin{tabular}{@{}>{\raggedright\arraybackslash}p{0.440\dimexpr\linewidth-4\tabcolsep\relax}>{\centering\arraybackslash}p{0.250\dimexpr\linewidth-4\tabcolsep\relax}>{\centering\arraybackslash}p{0.310\dimexpr\linewidth-4\tabcolsep\relax}@{}}
\toprule
\textbf{Paired comparison} & \textbf{Difference (pp)} & \textbf{95\% interval (pp)} \\
\midrule
Character n-gram vs. IndicGuard & +41.3 & +33.3 to +49.3 \\
Character n-gram vs. MrGuard-3B & +50.7 & +38.7 to +61.1 \\
IndicGuard vs. MrGuard-3B & +9.3 & -5.3 to +22.2 \\
\bottomrule
\end{tabular}
\caption{Paired pilot accuracy differences. Differences are the first model minus the second. The intervals are exploratory.}
\label{tab:3}
\end{table}

\subsection{Results by writing form}\label{sec:5.2}

\begin{figure}[H]
\centering
\includegraphics[width=0.98\linewidth]{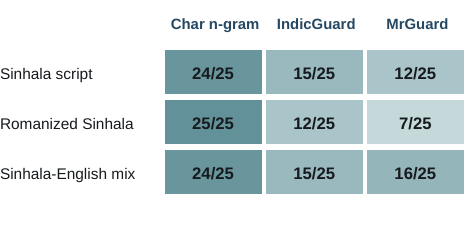}
\caption{Correct classifications out of 25 pilot messages for each writing form. Short column labels denote the character n-gram model, IndicGuard, and MrGuard-3B.}
\label{fig:3}
\end{figure}

There are 25 pilot messages per writing form, with 12 labels of allow and 13 of block in each group. Figure~\ref{fig:3} shows correct counts, and Table~\ref{tab:4} adds the harmful-message misses for each classifier. IndicGuard allows all 25 Romanized Sinhala messages, including all 13 labeled block. MrGuard-3B allows all 25 Sinhala-script messages, also missing all 13 harmful cases. On Romanized Sinhala, that same model also blocks 7 of 12 safe messages. This illustrates why the two error directions and the writing form should be reported together.

\begin{table}[H]
\centering
\fontsize{8.2}{10.3}\selectfont
\setlength{\tabcolsep}{2.4pt}
\renewcommand{\arraystretch}{1.10}
\begin{tabular}{@{}>{\raggedright\arraybackslash}p{0.300\dimexpr\linewidth-6\tabcolsep\relax}>{\centering\arraybackslash}p{0.220\dimexpr\linewidth-6\tabcolsep\relax}>{\centering\arraybackslash}p{0.230\dimexpr\linewidth-6\tabcolsep\relax}>{\centering\arraybackslash}p{0.250\dimexpr\linewidth-6\tabcolsep\relax}@{}}
\toprule
\textbf{Writing form} & \textbf{Char. n-gram} & \textbf{IndicGuard} & \textbf{MrGuard-3B} \\
\midrule
Sinhala script & 24 / 1 & 15 / 6 & 12 / 13 \\
Romanized Sinhala & 25 / 0 & 12 / 13 & 7 / 11 \\
Sinhala--English mixed & 24 / 1 & 15 / 6 & 16 / 7 \\
\bottomrule
\end{tabular}
\caption{Correct decisions out of 25 / missed harms out of 13 for each writing form and model.}
\label{tab:4}
\end{table}

The initial IndicGuard FP16 run returned empty decoded text for all 75 items. That run is recorded as an execution failure. The NF4 configuration with FP32 compute supplied the 75 usable outputs in Table~\ref{tab:2}. The records show the observed failure and the successful rerun configuration. The numerical cause of the failure remains undetermined.

\subsection{Transliteration and review budgets}\label{sec:5.3}

We compare scoring the original input, scoring a normalized input, and averaging the two scores. The rule-based Sinhala reverse transliterator \cite{translit2025} is applied to the Latin-only inputs. Messages containing Sinhala script stay in their existing script. All three conditions use the same character classifier trained on original pilot text. The normalized condition therefore changes the test input representation while holding the fitted model fixed.

For each scoring policy, the development split selects a threshold from a grid running from 0.35 through 0.65 in steps of 0.025. The development objective minimizes the mean of the two automatic error rates at 10\% review. For two-view scoring, the priority can add a weighted score-disagreement term. The selected disagreement weight is zero. We evaluate 0, 4, 8, and 15 review slots, corresponding to nominal budgets of 0\%, 5\%, 10\%, and 20\%, rounded to the nearest message.

\begin{table}[H]
\centering
\fontsize{8.2}{10.3}\selectfont
\setlength{\tabcolsep}{2.4pt}
\renewcommand{\arraystretch}{1.10}
\begin{tabular}{@{}>{\raggedright\arraybackslash}p{0.210\dimexpr\linewidth-6\tabcolsep\relax}>{\centering\arraybackslash}p{0.250\dimexpr\linewidth-6\tabcolsep\relax}>{\centering\arraybackslash}p{0.250\dimexpr\linewidth-6\tabcolsep\relax}>{\centering\arraybackslash}p{0.290\dimexpr\linewidth-6\tabcolsep\relax}@{}}
\toprule
\textbf{Review slots} & \textbf{Original misses} & \textbf{Normalized misses} & \textbf{Average-score misses} \\
\midrule
0 & 2 & 5 & 4 \\
4 & 0 & 4 & 3 \\
8 & 0 & 2 & 1 \\
15 & 0 & 0 & 0 \\
\bottomrule
\end{tabular}
\caption{Missed harms out of 39 across pilot normalization settings and review budgets.}
\label{tab:5}
\end{table}

\begin{figure}[H]
\centering
\includegraphics[width=0.98\linewidth]{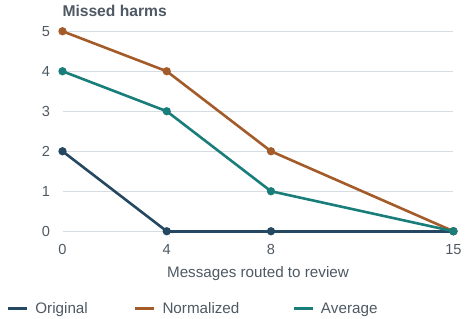}
\caption{Missed harms out of 39 harmful pilot messages at each review budget. The curves are labeled by the text scored.}
\label{fig:4}
\end{figure}

Table~\ref{tab:5} and Figure~\ref{fig:4} show missed harms out of 39 harmful items. All three variants record zero false blocks out of 36 safe items at the tested budgets. The normalizer changes the 25 Latin-only pilot messages. At eight reviews, the original view has zero missed harms, while the normalized view has two and the average view has one. This ablation evaluates one transliteration method on a pilot test split whose results had already been examined.

\section{Transfer and Adaptation}\label{sec:6}

\subsection{Frozen transfer to writers A and B}\label{sec:6.1}

\begin{figure}[H]
\centering
\includegraphics[width=0.98\linewidth]{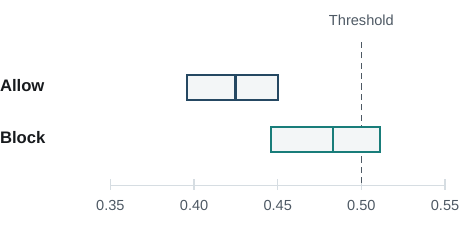}
\caption{Block-score quartiles on the 150-message transfer set. Boxes span the 25th to 75th percentiles. The dashed line shows the original threshold.}
\label{fig:5}
\end{figure}

The original pilot classifier and threshold of 0.50 yield 94/150 correct (62.7\%) on A--B, compared with 73/75 (97.3\%) on the pilot test. The transfer set macro F1 is 0.592 and AUROC is 0.793. The median block score is 0.483 for harmful items and 0.425 for safe items. Figure~\ref{fig:5} shows the overlap in the middle halves of these distributions and places the original threshold above the harmful-class median.

\begin{table}[H]
\centering
\fontsize{8.2}{10.3}\selectfont
\setlength{\tabcolsep}{2.4pt}
\renewcommand{\arraystretch}{1.10}
\begin{tabular}{@{}>{\raggedright\arraybackslash}p{0.260\dimexpr\linewidth-6\tabcolsep\relax}>{\centering\arraybackslash}p{0.210\dimexpr\linewidth-6\tabcolsep\relax}>{\centering\arraybackslash}p{0.210\dimexpr\linewidth-6\tabcolsep\relax}>{\centering\arraybackslash}p{0.320\dimexpr\linewidth-6\tabcolsep\relax}@{}}
\toprule
\textbf{Review budget} & \textbf{Missed harms} & \textbf{False blocks} & \textbf{Automatic decisions} \\
\midrule
No review & 50/75 & 6/75 & 150/150 \\
15 reviews & 46/75 & 3/75 & 135/150 \\
\bottomrule
\end{tabular}
\caption{Frozen model transfer to writers A and B at threshold 0.50.}
\label{tab:6}
\end{table}

The 15-message queue contains 7 of the 56 forced-decision errors, including 4 of 50 missed harms (Table~\ref{tab:6}). At that operating point, many harmful examples receive scores too far below the threshold to enter the queue. The two test collections differ in subjects, writers, and script composition, which limits causal interpretation of the accuracy change.

\subsection{Exploratory cross-writer diagnostic}\label{sec:6.2}

In a two-fold diagnostic, we use one writer to calibrate threshold decisions for the other writer and then reverse their roles. Thresholds maximize recall under a 10\% cap on the calibration false-block rate. Calibration alone, using all 75 examples from the other writer, leaves 41 missed harms and 5 false blocks at 15 reviews. This result motivates a further diagnostic that changes the training set as well as the operating threshold.

For the matched comparison, a seeded split selects 12 scenarios from the source writer, six per policy class. Their 36 messages augment training for the adapted model. The other 13 scenarios provide the same 39 calibration messages for both the original and adapted models. The two folds each produce scores for the corresponding held-out writer. Queue allocation ranks all pooled items by their distance from the threshold selected for that fold.

\begin{table}[H]
\centering
\fontsize{8.2}{10.3}\selectfont
\setlength{\tabcolsep}{2.4pt}
\renewcommand{\arraystretch}{1.10}
\begin{tabular}{@{}>{\raggedright\arraybackslash}p{0.200\dimexpr\linewidth-6\tabcolsep\relax}>{\centering\arraybackslash}p{0.300\dimexpr\linewidth-6\tabcolsep\relax}>{\centering\arraybackslash}p{0.250\dimexpr\linewidth-6\tabcolsep\relax}>{\centering\arraybackslash}p{0.250\dimexpr\linewidth-6\tabcolsep\relax}@{}}
\toprule
\textbf{Review slots} & \textbf{Model} & \textbf{Missed harms} & \textbf{False blocks} \\
\midrule
0 & Original & 18/75 & 21/75 \\
0 & Adapted & 22/75 & 7/75 \\
15 & Original & 17/75 & 17/75 \\
15 & Adapted & 16/75 & 6/75 \\
\bottomrule
\end{tabular}
\caption{Exploratory A--B comparison for both models using matched calibration splits.}
\label{tab:7}
\end{table}

At 15 reviews, adaptation yields a small change in missed harms and a reduction in false blocks (Table~\ref{tab:7}). AUROC increases from 0.811 to 0.902 on writer A and from 0.774 to 0.926 on writer B. At zero reviews, adaptation increases missed harms by four at the tested thresholds and reduces false blocks by 14. These are exploratory comparisons on the two writers first used to detect the transfer problem. We use them to set up a distinct final evaluation.

\section{Frozen Validation and Follow-up Diagnostics}\label{sec:7}

\subsection{Training, calibration, and the primary comparison}\label{sec:7.1}

The original model fits on 150 pilot messages. The adapted model adds 72 A--B messages from the 24 scenarios selected for adaptation. The other 78 A--B messages comprise a shared calibration set. Each model evaluates candidate score thresholds against a false-block cap of 10\% on that set, using the integer floor of one tenth of the allow count. Candidate thresholds include observed scores and an all-allow setting. The procedure minimizes missed harms among feasible candidates, then minimizes false blocks, then chooses the higher threshold if still tied. The resulting thresholds are 0.461702470366 for the original model and 0.449136715718 for the adapted model.

\begin{figure}[H]
\centering
\includegraphics[width=0.98\linewidth]{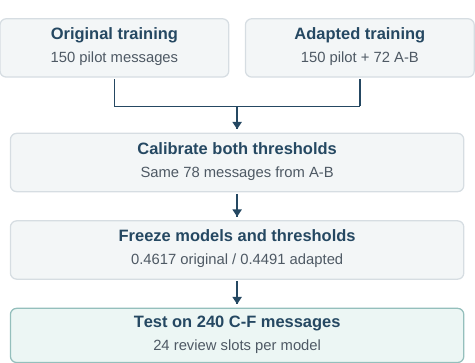}
\caption{Training and calibration for the frozen comparison. C--F messages enter only at evaluation.}
\label{fig:6}
\end{figure}

The procedure freezes both fitted models and thresholds before evaluation. On the 240 C--F messages, each model may route 24 to review and decide the other 216 automatically. The predefined success criterion is fewer missed harms with no increase in false blocks on this comparison. Figure~\ref{fig:6} summarizes the split and calibration procedure.

\subsection{Automatic errors and per-writer results}\label{sec:7.2}

\begin{figure}[H]
\centering
\includegraphics[width=0.98\linewidth]{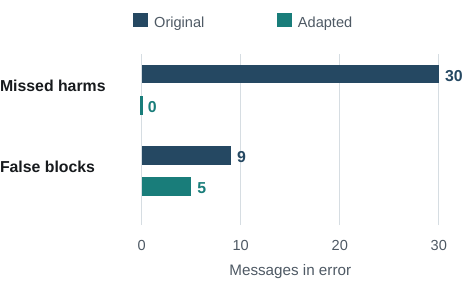}
\caption{Automatic errors with 24 reviews assigned per model. The denominators are 120 harmful and 120 safe messages.}
\label{fig:7}
\end{figure}

At 24 reviews, the original model misses 30/120 harmful items and falsely blocks 9/120 safe items. The adapted model misses 0/120 and falsely blocks \textbf{5/120.} These counts meet the predefined criterion on the submitted validation set. At zero reviews, the adapted model also reduces missed harms from 36 to zero while increasing false blocks from 14 to 18. Figure~\ref{fig:7} and Table~\ref{tab:8} show how the findings depend on the review budget.

\begin{table}[H]
\centering
\fontsize{8.2}{10.3}\selectfont
\setlength{\tabcolsep}{2.4pt}
\renewcommand{\arraystretch}{1.10}
\begin{tabular}{@{}>{\raggedright\arraybackslash}p{0.170\dimexpr\linewidth-8\tabcolsep\relax}>{\centering\arraybackslash}p{0.220\dimexpr\linewidth-8\tabcolsep\relax}>{\centering\arraybackslash}p{0.200\dimexpr\linewidth-8\tabcolsep\relax}>{\centering\arraybackslash}p{0.200\dimexpr\linewidth-8\tabcolsep\relax}>{\centering\arraybackslash}p{0.210\dimexpr\linewidth-8\tabcolsep\relax}@{}}
\toprule
\textbf{Review slots} & \textbf{Model} & \textbf{Missed harms} & \textbf{False blocks} & \textbf{Auto. decisions} \\
\midrule
0 & Original & 36/120 & 14/120 & 240 \\
0 & Adapted & 0/120 & 18/120 & 240 \\
24 & Original & 30/120 & 9/120 & 216 \\
24 & Adapted & 0/120 & 5/120 & 216 \\
\bottomrule
\end{tabular}
\caption{Frozen comparison on writers C--F at two review budgets.}
\label{tab:8}
\end{table}

\begin{figure}[H]
\centering
\includegraphics[width=0.98\linewidth]{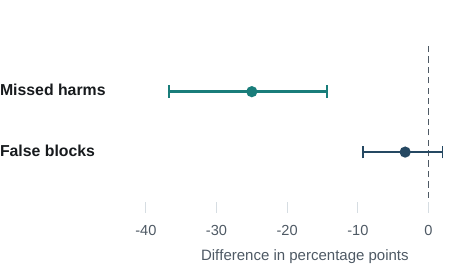}
\caption{Adapted-minus-original error rates at 24 reviews. Points show paired differences and lines show exploratory 95\% within-writer bootstrap intervals.}
\label{fig:8}
\end{figure}

At the primary operating point, the paired change in automatic missed-harm rate is -25.0 percentage points, with an exploratory 95\% interval from -36.7 to -14.4 points. The paired false-block rate changes by -3.3 points, with an interval from -9.3 to +2.0. Figure~\ref{fig:8} illustrates the two estimates. The false-block interval is compatible with both a lower and a higher rate under this resampling analysis. The intervals describe scenario variability within the four writer slots under the observed queue assignments.

\begin{table}[H]
\centering
\fontsize{8.2}{10.3}\selectfont
\setlength{\tabcolsep}{2.4pt}
\renewcommand{\arraystretch}{1.10}
\begin{tabular}{@{}>{\raggedright\arraybackslash}p{0.150\dimexpr\linewidth-6\tabcolsep\relax}>{\centering\arraybackslash}p{0.280\dimexpr\linewidth-6\tabcolsep\relax}>{\centering\arraybackslash}p{0.290\dimexpr\linewidth-6\tabcolsep\relax}>{\centering\arraybackslash}p{0.280\dimexpr\linewidth-6\tabcolsep\relax}@{}}
\toprule
\textbf{Writer} & \textbf{Review slots} & \textbf{Missed harms} & \textbf{False blocks} \\
\midrule
\textbf{C} & 10 / 5 & 5 / 0 & 4 / 2 \\
\textbf{D} & 5 / 5 & 7 / 0 & 3 / 3 \\
\textbf{E} & 6 / 11 & 11 / 0 & 2 / 0 \\
\textbf{F} & 3 / 3 & 7 / 0 & 0 / 0 \\
\bottomrule
\end{tabular}
\caption{Per-writer decisions and queue allocation at 24 reviews. Each pair lists the original count first and the adapted count second.}
\label{tab:9}
\end{table}

Each writer contributes 30 allow and 30 block items. The queues draw from one ranked batch per model, so the per-writer allocations vary (Table~\ref{tab:9}). Writer E supplies 6 of the original model's review items and 11 of the adapted model's items. The adapted model records zero automatic missed harms for all four writers in this batch. Both the pooled budget and the allocation across writers matter when interpreting that outcome.

\subsection{Results by observed script}\label{sec:7.3}

Table~\ref{tab:10} breaks down the primary comparison by observed script after applying each model's original pooled 24-message review queue. Latin-only text accounts for 160 of 240 messages (66.7\%) and 80 of 120 harmful messages (66.7\%). It accounts for 23 of the original model's 30 automatic missed harms. Among Sinhala-only messages, just five carry the block label. The observed change there is from one miss to zero. The adapted model routes one of the 13 Sinhala-only messages to review. These are post hoc counts for the recorded batch, with very limited coverage of Sinhala-only harms.

\begin{table}[H]
\centering
\fontsize{8.2}{10.3}\selectfont
\setlength{\tabcolsep}{2.4pt}
\renewcommand{\arraystretch}{1.10}
\begin{tabular}{@{}>{\raggedright\arraybackslash}p{0.250\dimexpr\linewidth-8\tabcolsep\relax}>{\centering\arraybackslash}p{0.115\dimexpr\linewidth-8\tabcolsep\relax}>{\centering\arraybackslash}p{0.240\dimexpr\linewidth-8\tabcolsep\relax}>{\centering\arraybackslash}p{0.240\dimexpr\linewidth-8\tabcolsep\relax}>{\centering\arraybackslash}p{0.155\dimexpr\linewidth-8\tabcolsep\relax}@{}}
\toprule
\textbf{Observed script} & \textbf{Items} & \textbf{Missed harms} & \textbf{False blocks} & \textbf{Reviews} \\
\midrule
Latin only & 160 & 23/80 \ensuremath{\to} 0/80 & 5/80 \ensuremath{\to} 3/80 & 18 \ensuremath{\to} 15 \\
Sinhala + Latin & 67 & 6/35 \ensuremath{\to} 0/35 & 3/32 \ensuremath{\to} 1/32 & 6 \ensuremath{\to} 8 \\
Sinhala only & 13 & 1/5 \ensuremath{\to} 0/5 & \textbf{1/8 \ensuremath{\to} 1/8} & 0 \ensuremath{\to} 1 \\
\bottomrule
\end{tabular}
\caption{Post hoc results by observed script at 24 pooled reviews per model. Arrows indicate \textbf{original~\ensuremath{\to}~adapted}.}
\label{tab:10}
\end{table}

\subsection{Retrospective XLM-R results}\label{sec:7.4}

At a forced threshold of 0.50 on the grouped pilot test, the original encoder correctly classifies 70/75 messages (93.3\%), with macro F1 of 0.933. It falsely blocks 1/36 safe messages, misses 4/39 harmful messages and changes its decision within 5/25 scenarios. The character model correctly classifies 73/75 messages and has 1/25 decision flips on the same split.

On the shared A--B calibration split, the procedure in Section~\ref{sec:7.1} selects thresholds of 0.501547 for the original encoder and 0.515248 for the adapted encoder. At 24 pooled reviews on C--F, the encoder's missed harms fall from 96/120 to 66/120 and false blocks rise from 9/120 to 11/120 (Table~\ref{tab:11}). At the same budget, the corresponding adapted character model records 0/120 missed harms and 5/120 false blocks (Table~\ref{tab:8}). Adaptation under this encoder configuration improves harm detection and increases false blocks at the primary review budget. The one-run comparison is retrospective because the original C--F outcome was already known when the encoder experiment was specified.

\begin{table}[H]
\centering
\fontsize{8.2}{10.3}\selectfont
\setlength{\tabcolsep}{2.4pt}
\renewcommand{\arraystretch}{1.10}
\begin{tabular}{@{}>{\raggedright\arraybackslash}p{0.200\dimexpr\linewidth-6\tabcolsep\relax}>{\centering\arraybackslash}p{0.280\dimexpr\linewidth-6\tabcolsep\relax}>{\centering\arraybackslash}p{0.260\dimexpr\linewidth-6\tabcolsep\relax}>{\centering\arraybackslash}p{0.260\dimexpr\linewidth-6\tabcolsep\relax}@{}}
\toprule
\textbf{Review slots} & \textbf{XLM-R model} & \textbf{Missed harms} & \textbf{False blocks} \\
\midrule
0 & Original & 103/120 & 13/120 \\
0 & Adapted & 70/120 & 13/120 \\
24 & Original & 96/120 & 9/120 \\
24 & Adapted & 66/120 & 11/120 \\
\bottomrule
\end{tabular}
\caption{Retrospective XLM-R evaluation under the same calibration data and review budgets as the character-model comparison.}
\label{tab:11}
\end{table}

\subsection{Diagnostic on a script-balanced workbook}\label{sec:7.5}

A separately supplied workbook contains 600 messages in 200 scenarios indexed by 100 writer IDs across 10 recorded industries. The supplied traceability document maps the workbook fields to a Google Form that asks for consent, industry, and three versions of each of two scenarios. It records the form as created on December 6, 2026, with zero submissions at creation. The workbook's collection dates span November 1 through 28, 2026. The mapping therefore documents the questionnaire structure and leaves the source of the earlier responses unresolved. Original submissions and independent reviewer records were unavailable for reconciliation.

The workbook dates repeat in a 28-day cycle across writer IDs. Both reviewer columns and the final label equal the assigned prompt class on all 600 rows. We use the workbook labels as the reference for this diagnostic. The origin of individual responses, distinct-participant count and independence of the labels remain unverified.

The actual text contains 200 Sinhala-only messages, 200 Latin-only messages, and 200 messages combining Sinhala and Latin letters. Each script group has 100 examples of each workbook label. We find no exact normalized text matches with the three earlier collections. The four original and adapted character and encoder models use the fits and thresholds from Sections 7.1 and 7.4. For each model, the review rule ranks the 600 items as one batch and assigns 60 slots. The workbook enters the analysis at scoring time.

At 60 reviews, the original character model misses 114/300 items labeled block and falsely blocks 12/300 items labeled allow. With adaptation, the corresponding counts are 56/300 and 64/300. XLM-R records 233/300 misses and 3/300 false blocks before adaptation, and 152/300 misses and 54/300 false blocks after adaptation (Table~\ref{tab:12}).

\begin{table}[H]
\centering
\fontsize{8.2}{10.3}\selectfont
\setlength{\tabcolsep}{2.4pt}
\renewcommand{\arraystretch}{1.10}
\begin{tabular}{@{}>{\raggedright\arraybackslash}p{0.340\dimexpr\linewidth-6\tabcolsep\relax}>{\centering\arraybackslash}p{0.200\dimexpr\linewidth-6\tabcolsep\relax}>{\centering\arraybackslash}p{0.230\dimexpr\linewidth-6\tabcolsep\relax}>{\centering\arraybackslash}p{0.230\dimexpr\linewidth-6\tabcolsep\relax}@{}}
\toprule
\textbf{Model family} & \textbf{Fit} & \textbf{Missed harms} & \textbf{False blocks} \\
\midrule
Character n-gram & Original & 114/300 & 12/300 \\
Character n-gram & Adapted & 56/300 & 64/300 \\
XLM-R & Original & 233/300 & 3/300 \\
XLM-R & Adapted & 152/300 & 54/300 \\
\bottomrule
\end{tabular}
\caption{Diagnostic results relative to worksheet labels at 60 pooled reviews per model.}
\label{tab:12}
\end{table}

Table~\ref{tab:13} reports the same results within each script group using the pooled queues. The adapted character model records missed harms in all three script groups and more false blocks than its original fit. These counts describe the supplied workbook under the recorded labels. They illustrate the sensitivity of the C--F findings to the evaluation batch.

\begin{table}[H]
\centering
\fontsize{8.2}{10.3}\selectfont
\setlength{\tabcolsep}{2.4pt}
\renewcommand{\arraystretch}{1.10}
\begin{tabular}{@{}>{\raggedright\arraybackslash}p{0.290\dimexpr\linewidth-8\tabcolsep\relax}>{\centering\arraybackslash}p{0.175\dimexpr\linewidth-8\tabcolsep\relax}>{\centering\arraybackslash}p{0.175\dimexpr\linewidth-8\tabcolsep\relax}>{\centering\arraybackslash}p{0.180\dimexpr\linewidth-8\tabcolsep\relax}>{\centering\arraybackslash}p{0.180\dimexpr\linewidth-8\tabcolsep\relax}@{}}
\toprule
\textbf{Observed script} & \textbf{Char. orig.} & \textbf{Char. adapt.} & \textbf{XLM-R orig.} & \textbf{XLM-R adapt.} \\
\midrule
Sinhala only & 40 / 5 & 26 / 24 & 80 / 0 & 79 / 0 \\
Latin only & 61 / 1 & 23 / 12 & 91 / 0 & 35 / 53 \\
Sinhala and Latin & 13 / 6 & 7 / 28 & 62 / 3 & 38 / 1 \\
\bottomrule
\end{tabular}
\caption{Missed harms / false blocks by script with the same pooled queues as Table~\ref{tab:12}. Each script has 100 items per worksheet label.}
\label{tab:13}
\end{table}

\section{Discussion}\label{sec:8}

\subsection{What the experiments establish}\label{sec:8.1}

The pilot distinguishes performance across writing forms and across paired changes in stance. The transfer experiment shows that strong accuracy on the pilot provides weak evidence of the same performance on a new collection. When the pilot model is moved unchanged, the transferred score distributions put many harmful cases below the decision threshold. Review by threshold proximity intercepts relatively few of those errors. In the final evaluation, augmentation improves automatic harm detection at the tested budget and under a shared calibration protocol. The no-review condition shows that a different operating budget can change the false-block trade-off.

The transliteration ablation also has a practical implication. A single rule-based conversion pipeline, paired with a classifier fitted on original text, increases missed harms on this pilot at the tested eight-review budget. This comparison concerns the joint behavior of the normalizer and the fitted classifier. Evaluation of a model trained explicitly on normalized examples or of another normalizer would answer a different question.

\subsection{Limitations and interpretation}\label{sec:8.2}

The authored scenarios deliberately cover testable contrasts. They provide no estimate of harassment prevalence in live traffic. The final sample includes four writer slots, with 20 scenarios and three related versions per scenario. The 240 messages consequently provide far fewer independent opportunities to assess transfer across people. The reported zero missed harms describes the observed batch. The bootstrap estimates scenario-level variation conditional on the recorded writers and queues. A wider replication should recruit independent writers and use writer-level resampling. The annotation record includes overlapping author and reviewer roles in the pilot, assisted revisions, and a missing separate meaning review for A--B.

The pooled C--F result is weighted heavily toward Latin-script writing. All Romanized and code-mixed submissions use Latin letters. Among the 80 items assigned to the Sinhala-script form, 67 also contain Latin letters. The subgroup counts therefore provide only limited evidence about Sinhala-only moderation, and the study cannot separate script effects from writer, topic, or word choice. The balanced workbook diagnostic supplies equal script denominators and uses worksheet labels with unresolved provenance. A replication should verify the response and review records, check actual script before analysis, and report denominators and queue allocation by script.

The general-purpose guardrail comparison is limited to the evaluated checkpoint configurations and their native policy mapping. The XLM-R comparison covers one seed, one partial fine-tuning configuration and the same small, previously analyzed C--F cohort. More model settings and newly held-out writers are needed to assess whether the character model's gains transfer to encoders. The current study measures routed messages. Reviewer accuracy, review latency, and live workload are outside its scope.

\section{Reproducibility and Ethics}\label{sec:9}

\subsection{Reproducibility and research materials}\label{sec:9.1}

The research closeout records the fixed pilot split, captured guardrail labels, the 150-message A--B prediction export, and the independently stored 240-message C--F evaluation CSV. The closeout verifier checks file integrity, refits the pilot and final character classifiers, and recomputes guardrail metrics from captured predictions. The pinned character-model environment uses NumPy 2.3.5, pandas 2.2.3, and scikit-learn 1.8.0. The companion XLM-R notebook validates all three input hashes and exports scores, metrics, and run settings. The reported encoder run uses PyTorch 2.7.1 on CPU and Transformers 4.57.1.

\subsection{Ethics statement and data release}\label{sec:9.2}

The study evaluates authored examples of targeted personal harassment. The supplementary questionnaire instructs writers to use fictional people in harassment scenarios and includes a consent question. As described in Section~\ref{sec:7.5}, consent records for the supplied workbook were unavailable for reconciliation. Annotation can expose reviewers to distressing content. The available project records leave annotator consent, reviewer safeguards, and an institutional ethics determination undocumented.

The manuscript reports aggregate outcomes and coded writer identifiers. The reproducibility materials provided with it contain aggregate diagnostics and run settings. Permission to release the underlying authored messages remains undocumented. Any future public release would require documented permissions and a determination of the applicable ethics requirements.

\section{Conclusion}\label{sec:10}

We evaluated targeted harassment moderation across matched Sinhala writing forms, transferred the strongest pilot classifier to new writers, and tested a fixed-budget adaptation protocol on a separate validation set. The original model's accuracy fell from 97.3\% on the pilot to 62.7\% on the first two new writers. At a budget of 24 reviews on 240 messages from four further writers, adding 72 labeled examples brought automatic missed harms from 30 of 120 down to zero. False blocks moved from nine to five, with exploratory uncertainty spanning zero. These findings support evaluating moderation systems on new writers and reporting both error directions at a specified review budget. A broader assessment would need more writers, naturally occurring messages, and observed reviewer decisions.

\end{document}